\documentclass[10pt,twocolumn]{article}
\usepackage[margin=0.75in]{geometry}
\usepackage[T1]{fontenc}
\usepackage{lmodern}
\usepackage{amsmath,amssymb,amsthm}
\usepackage{bm}
\usepackage{graphicx}
\usepackage{tikz}
\usetikzlibrary{arrows.meta,positioning}
\usepackage{booktabs}
\usepackage{multirow}
\usepackage[numbers,sort&compress]{natbib}
\usepackage{xcolor}
\usepackage{hyperref}
\usepackage{cleveref}

\newcommand{\anc}{\operatorname{an}}
\newcommand{\pa}{\operatorname{pa}}
\newcommand{\indep}{\perp\!\!\!\perp}

\newtheorem{definition}{Definition}
\newtheorem{proposition}{Proposition}
\newtheorem{corollary}{Corollary}

\title{Causal Discovery under Endogenous Contexts:\\Predictable Ancestor Errors and Reweighting Limits}
\author{Yangming Lee\\RoCAL, Rochester Institute of Technology}
\date{\today}

\begin{document}
\maketitle

\begin{abstract}
Multi-context causal discovery methods typically assume that the context variable indexing regimes is exogenous to the observed system (Joint Causal Inference Assumption~1). In selective breeding, clinical care, and closed-loop control, this assumption routinely fails because regimes are chosen in response to system variables. We show that relaxing context exogeneity breaks standard structure learning in three distinct forms: conditioning on a selected subpopulation (F1), inheriting selection-induced linkage disequilibrium across generations (F2), and treating state-dependent actions as exogenous inputs in time series (F3). Rather than degrading the graph uniformly, these errors concentrate at predictable locations---the ancestors of the variable driving context selection---either as spurious adjacencies in single-regime analyses, between-regime dependencies when data are pooled, or false intervention targets in unknown-target methods such as UT-IGSP. We extend ignorable-selection conditions from quantitative genetics to causal structure learning and establish a sharp boundary for inverse-probability weighting (IPW): under probit selection, the weights have finite variance if and only if the selection noise exceeds the selected trait's standard deviation ($s > 1$, or $s = 1$ with selection proportion $p > 1/2$). Where reweighting is impossible or has infinite variance, a Pearson--Aitken candidate-pool correction, which extrapolates the selected covariance from the selection variable recorded for all candidates, removes the bias under linear Gaussian dependence, including under hard truncation. We introduce paired diagnostics that localize the errors and evaluate all of this on synthetic benchmarks and on a reproducible semi-synthetic benchmark seeded with real autotetraploid alfalfa genotypes; on the public alfalfa selection panel itself, selection-induced linkage disequilibrium cannot be separated from drift.
\end{abstract}

\section{Introduction}\label{sec:intro}

\paragraph{Problem.} Multi-context causal discovery methods use regime indicators to orient causal edges under the foundational assumption that the variable indexing regimes is exogenous to the system under study (JCI Assumption~1; \citealp{mooij2020jci,hauser2012gies,squires2020utigsp}). Across empirical sciences and engineering, however, regimes are frequently determined \emph{by} the system itself. In plant and animal breeding, only candidates whose target phenotype or selection index exceeds a threshold are retained for full phenotyping or intermated to produce the next cycle. In clinical care, physicians initiate vasopressors, ventilation, or laboratory panels in direct response to a patient's deteriorating vital signs. In closed-loop control, a feedback policy continuously sets actions as a function of the observed system state \citep{TII18Cooperative,TII20discrete,Frontiers23DCL}.

\paragraph{What goes wrong.} When the context depends on a target variable $T$ inside the system, standard causal discovery algorithms fail in three distinct ways depending on how the context enters the data generating process (\cref{sec:formalization}): conditioning on selected units within a generation (F1), propagating selection-induced genetic disequilibrium to offspring populations (F2), and treating state-triggered actions as exogenous interventions over time (F3). Crucially, the resulting structural errors are not diffuse across the graph. They concentrate specifically among the causal ancestors of $T$, $\anc(T)$, and their magnitude is governed by the strength and noise of the selection rule. While it is well known that unmeasured confounding and selection bias degrade causal discovery in general, our central point is that under endogenous contexts both the \emph{location} of the false edges and the \emph{feasibility boundary} of statistical corrections can be characterized in advance.

\paragraph{Contributions.}
\begin{enumerate}
\item A unified graphical formalization of within-regime selection bias (F1), inherited trans-generational confounding via the Bulmer effect (F2), and state-dependent policy confounding (F3) as three structural violations of JCI Assumption~1 (\cref{sec:formalization}).
\item Two identifiability propositions that extend the quantitative-genetics concept of ignorable selection to causal structure learning, paired with a sharp finite-variance boundary for inverse-probability weighting (IPW): under probit selection, reweighting has finite variance if and only if the selection noise exceeds the selected trait's standard deviation (\cref{sec:identifiability}). Where reweighting fails, a Pearson--Aitken candidate-pool correction remains valid under linear Gaussian dependence, including hard truncation (\cref{sec:corrections,sec:synthetic}).
\item Paired structure-learning diagnostics that localize endogenous-context errors: excess false adjacencies among $\anc(T)$ relative to unselected data on the same graph, and the migration of $\anc(T)$ into the estimated intervention targets of unknown-target methods such as UT-IGSP (\cref{sec:corrections,sec:synthetic}).
\item A fully reproducible semi-synthetic benchmark incorporating a mechanistic autotetraploid genetic layer seeded with real alfalfa (\emph{Medicago sativa}~L.) genotypes, alongside an empirical test on the public multi-cycle divergent selection panel, which shows that selection cannot be separated from drift in genotype data at this scale (\cref{sec:alfalfa}).
\item An ongoing clinical evaluation design testing cross-hospital physiological invariance against hospital-specific treatment policies in intensive-care time series (\cref{sec:eicu}).
\end{enumerate}

\section{Endogenous contexts}\label{sec:formalization}

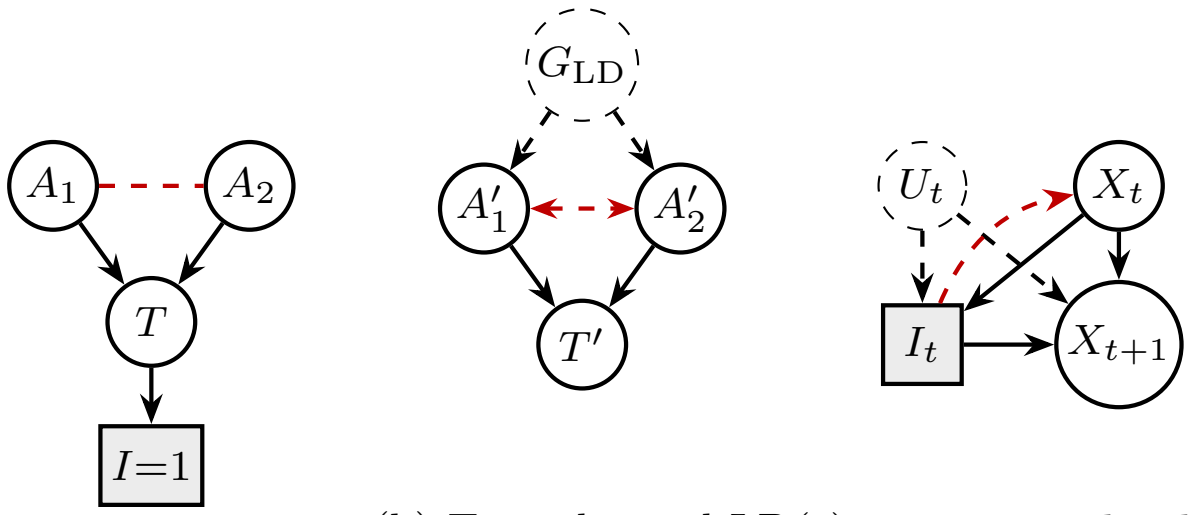
\begin{figure}[t]
\centering
\footnotesize
\begin{tikzpicture}[
    node distance=0.85cm and 0.9cm,
    var/.style={circle, draw=black, thick, minimum size=0.58cm, inner sep=1pt},
    ctx/.style={rectangle, draw=black, thick, fill=gray!15, minimum size=0.52cm, inner sep=2pt},
    lat/.style={circle, draw=black, dashed, minimum size=0.58cm, inner sep=1pt},
    arr/.style={-{Stealth[length=2mm]}, thick},
    spur/.style={{Stealth[length=1.8mm]}-{Stealth[length=1.8mm]}, dashed, red!75!black, thick},
    undirected/.style={dashed, red!75!black, thick}
]
\begin{scope}[xshift=0cm]
\node[var] (a1) at (-0.65, 1.2) {$A_1$};
\node[var] (a2) at (0.65, 1.2) {$A_2$};
\node[var] (t1) at (0, 0.3) {$T$};
\node[ctx] (i1) at (0, -0.65) {$I{=}1$};
\draw[arr] (a1) -- (t1);
\draw[arr] (a2) -- (t1);
\draw[arr] (t1) -- (i1);
\draw[undirected] (a1) -- (a2);
\node[align=center] at (0, -1.25) {(a) \textbf{F1}: collider opened\\at $I=1$};
\end{scope}

\begin{scope}[xshift=2.85cm]
\node[lat] (g) at (0, 2.0) {$G_{\mathrm{LD}}$};
\node[var] (b1) at (-0.65, 1.05) {$A_1'$};
\node[var] (b2) at (0.65, 1.05) {$A_2'$};
\node[var] (t2) at (0, 0.15) {$T'$};
\draw[arr, dashed] (g) -- (b1);
\draw[arr, dashed] (g) -- (b2);
\draw[arr] (b1) -- (t2);
\draw[arr] (b2) -- (t2);
\draw[spur] (b1) -- (b2);
\node[align=center] at (0, -1.25) {(b) \textbf{F2}: inherited LD\\in offspring};
\end{scope}

\begin{scope}[xshift=5.75cm]
\node[lat] (u) at (-0.65, 1.2) {$U_t$};
\node[var] (xt) at (0.65, 1.2) {$X_t$};
\node[ctx] (it) at (-0.65, 0.15) {$I_t$};
\node[var] (xt1) at (0.65, 0.15) {$X_{t+1}$};
\draw[arr, dashed] (u) -- (it);
\draw[arr, dashed] (u) -- (xt1);
\draw[arr] (xt) -- (xt1);
\draw[arr] (xt) -- (it);
\draw[arr] (it) -- (xt1);
\draw[arr, red!75!black, dashed, bend left=28] (it) to (xt);
\node[align=center] at (0, -1.25) {(c) \textbf{F3}: reversed policy\\\& latent state $U_t$};
\end{scope}
\end{tikzpicture}
\caption{Three forms of endogenous contexts in the augmented graph $G^+$ and the spurious structures they induce (red dashed). (a) Conditioning on selected units ($I=1$) couples ancestors $A_1, A_2 \in \anc(T)$. (b) Parental selection induces negative linkage disequilibrium ($G_{\mathrm{LD}}$) inherited by offspring traits $A_1', A_2'$. (c) Treating state-dependent action $I_t$ as exogenous reverses $X_t \to I_t$ and confounds $I_t \to X_{t+1}$ when policy input $U_t$ is latent or undersampled.}
\label{fig:forms}
\end{figure}

\paragraph{Augmented graph.} Let the system variables $X = (X_1,\dots,X_d)$ follow a structural causal model over a directed acyclic graph (DAG) $G$. A context variable $I$ indexes the observational or experimental regime (e.g., selection status, breeding generation, or clinical action). Following \citet{mooij2020jci}, the augmented graph $G^+$ incorporates $I$ as a node alongside $X$. JCI Assumption~1 requires that no system variable is an ancestor of $I$ in $G^+$. We relax this assumption by allowing $I$ to have parents in $X$, denoting the direct system inputs to the context by $T = \pa_{G^+}(I) \cap X$. In the canonical single-trait setting, $T$ is a single target node whose ancestors in $G$ are $\anc(T)$. Relaxing exogeneity produces three distinct structural forms (\cref{fig:forms}).

\begin{definition}[F1: conditioning on an endogenous context]
Only units with $I = 1$ are observed or analysed, where $I$ depends on $X_T$. Because $I$ is a common descendant of $T$ and every node in $\anc(T)$, conditioning on $I = 1$ opens collider paths at $I$ and induces spurious conditional dependencies among $\anc(T) \cup \{T\}$ (Berkson's bias).
\end{definition}

\begin{definition}[F2: an endogenous context inherited by offspring]
Units satisfying $I = 1$ in a parent generation are intermated to form the next population. Truncation or threshold selection on $X_T$ induces negative linkage disequilibrium among the genetic loci causal for $T$ and $\anc(T)$ \citep{bulmer1971}. Because meioses transmit this disequilibrium to the offspring, the additive genetic components of $\anc(T) \cup \{T\}$ become correlated within the offspring regime, acting as a latent confounder that violates causal sufficiency even before any selection takes place in the offspring generation.
\end{definition}

\begin{definition}[F3: an endogenous context treated as an exogenous cause]
In a dynamical system, $I_t$ is an action or measurement decision determined by the system state at time $t$, $X_t \to I_t \to X_{t+1}$, but is entered into discovery as an exogenous regime or intervention node. The estimated effect of $I_t$ absorbs the causal effect of the state when at least one of three conditions holds:
(i) the policy depends on a latent or unrecorded state variable $U_t$ (such as internal memory states in adaptive recurrent neural controllers; \citealp{IROS17RNNAdaptiveness,ICRA18RNNPlan});
(ii) actions are updated on a finer timescale than the measurement sampling interval ($m > 1$); or
(iii) the policy is near-deterministic, violating positivity.
Conversely, when the policy inputs are fully observed, decisions occur at the sampling times ($m = 1$), and the policy is stochastic (e.g.\ via injected control randomness; \citealp{TII18Random}), sequential ignorability holds \citep{robins1986} and the causal graph is identifiable; this serves as our negative control.
\end{definition}

\section{Related work}\label{sec:related}

\paragraph{Multi-context and interventional discovery.} Joint Causal Inference (JCI; \citealp{mooij2020jci}), GIES \citep{hauser2012gies}, and UT-IGSP \citep{squires2020utigsp} pool multiple regimes to orient causal edges, assuming that regime indicators are not caused by system variables (JCI Assumption~1). J-PCMCI+ \citep{gunther2023jpcmci} extends pooled context discovery to time series under the same exogeneity restriction. While \citet[Section~3.1]{mooij2020jci} and \citet{versteeg2022local} note that context nodes can represent endogenous selection variables when JCI Assumption~1 is dropped, to our knowledge prior work has not shown that the resulting false adjacencies and false intervention targets concentrate on $\anc(T)$, nor derived the finite-variance boundary for reweighting.

\paragraph{Selection bias and missing data.} FCI accounts for selection bias within a single regime via PAG-level orientation rules \citep{spirtes2000causation}, while graphical recoverability results \citep{bareinboim2012selection,bareinboim2014recovering} address causal effect identification rather than structure learning. Missing-data structure learning methods \citep{mohan2013missing,tu2019mvpc} model explicit missingness indicators, which parallel measurement-selection mechanisms in F1 and F3 when unselected traits are unrecorded. In computational biology, graph convolutional and graph representation learning models are also widely used to infer molecular and disease association networks from observational cohorts \citep{PLOS20GCNCDA,BIB22iGRLCDA}, where unaccounted cohort selection can similarly conflate Berkson-induced ancestor correlations with direct links.

\paragraph{Quantitative genetics.} In mixed-model breeding theory, selection is ignorable for likelihood and Bayesian parameter estimation when all selection records are conditioned on \citep{henderson1975,gianola1986,im1989}. Structural equation models for recursive phenotypes \citep{gianola2004,valente2010} separate additive genetic covariance from residual covariance within a population, and \citet{bulmer1971} established that selection generates negative linkage disequilibrium across causal loci. However, how Bulmer disequilibrium creates trans-generational confounding for causal graph recovery (F2), and when genomic covariance separation fails under selection, have not been examined in causal discovery.

\paragraph{Time series and feedback.} Temporal causal discovery under subsampling \citep{danks2013undersampled,gong2015subsampled,hyttinen2016subsampled} characterizes how coarse measurement intervals alias lagged paths, whereas g-methods \citep{robins1986} adjust for observed time-varying confounding in treatment effect estimation. Form F3 connects these threads by isolating when state-dependent policies corrupt learned time-series graphs.

\section{Identifiability}\label{sec:identifiability}

We distinguish two observation regimes. In the \emph{two-phase regime} (common in selective breeding and screening), a known target variable $X_T$ and the selection indicator $I \in \{0, 1\}$ are recorded for all candidates ($I \in \{0, 1\}$), whereas the remaining traits $X_{\setminus T}$ are measured only on selected units ($I = 1$). These observations directly identify $P(X_T)$, $\pi(x_T) = P(I = 1 \mid X_T = x_T)$, $p = P(I = 1)$, and $P(X_{\setminus T} \mid X_T, I = 1)$ under the selection assumption $I \indep X_{\setminus T} \mid X_T$ (which holds whenever selection acts on $X_T$ plus noise independent of $X$). In the \emph{full-observation regime}, the entire vector $X$ and $I$ are recorded for all units ($I \in \{0, 1\}$).

\begin{proposition}[two-phase regime: ignorable selection and Pearson--Aitken extrapolation]\label{prop:ignorable}
Suppose $\mathrm{ch}_{G^+}(I) = \emptyset$, $P(X)$ is Markov and faithful to $G$, $I \indep X_{\setminus T} \mid X_T$, $X_T$ is recorded for all candidates ($I \in \{0, 1\}$), and $X_{\setminus T}$ is recorded for selected units ($I = 1$).
\begin{enumerate}
\item[(a)] \emph{Nonparametric identifiability under positivity:} If $\pi(x_T) = P(I = 1 \mid X_T = x_T) > 0$ almost everywhere on the support of $X_T$, then $P(X_{\setminus T} \mid X_T = x_T, I = 1) = P(X_{\setminus T} \mid X_T = x_T)$ is defined for almost all $x_T$, and the unselected joint distribution is identified via $P(X) = P(X_T)\,P(X_{\setminus T} \mid X_T, I = 1)$, recovering the observational Markov equivalence class of $G$. When $\pi(x_T) = 0$ on a set of positive probability (truncation), $P(X_{\setminus T} \mid X_T = x_T, I = 1)$ is undefined on that set and $P(X)$ is not nonparametrically identifiable.
\item[(b)] \emph{Parametric identifiability without positivity (Pearson--Aitken):} If $X$ follows a linear Gaussian SEM (or, more generally, $\mathbb{E}[X_{\setminus T} \mid X_T]$ is linear and $\operatorname{Cov}(X_{\setminus T} \mid X_T)$ is constant in $X_T$), the regression slopes $\Sigma_{\cdot T}/\sigma_T^2$ and conditional covariance $\Sigma_{\setminus T \mid T}$ are invariant to arbitrary selection on $X_T$ with $\sigma_{T,\mathrm{sel}}^2 = \operatorname{Var}(X_T \mid I = 1) > 0$, even when positivity fails. Consequently, for all $s \ge 0$---including hard truncation ($s = 0$)---the unselected covariance matrix $\Sigma$ and the observational Markov equivalence class of $G$ are uniquely identified from the candidate-pool variance $\sigma_T^2 = \operatorname{Var}(X_T)$ and the selected-population covariance $\Sigma_{\mathrm{sel}} = \operatorname{Cov}(X \mid I = 1)$ via the Pearson--Aitken formula \citep{pearson1903,aitken1935,lawley1943}:
\[
\Sigma = \Sigma_{\mathrm{sel}} + \frac{\sigma_T^2 - \sigma_{T,\mathrm{sel}}^2}{\sigma_{T,\mathrm{sel}}^4}\,\Sigma_{\mathrm{sel},\,\cdot T}\,\Sigma_{\mathrm{sel},\,T\cdot}.
\]
\end{enumerate}
\end{proposition}

\begin{proof}
\emph{Part (a):} For every $x_T$ with $\pi(x_T) > 0$, Bayes' rule and $I \indep X_{\setminus T} \mid X_T$ give
\[
P(x_{\setminus T} \mid x_T, I = 1)
= \frac{P(I = 1 \mid x_{\setminus T}, x_T)\,P(x_{\setminus T} \mid x_T)}{P(I = 1 \mid x_T)}
= P(x_{\setminus T} \mid x_T).
\]
If $\pi > 0$ almost everywhere on the support of $X_T$, this holds for $P(X_T)$-almost every $x_T$, so $P(X) = P(X_T)\,P(X_{\setminus T} \mid X_T, I = 1)$ is a functional of the observed data, and its conditional independences determine the Markov equivalence class of $G$ \citep{spirtes2000causation}. Conversely, if $A = \{x_T : \pi(x_T) = 0\}$ has $P(X_T \in A) > 0$, any distribution $P'$ agreeing with $P$ on $P(X_T)$, $P(I \mid X_T)$, and $P(X_{\setminus T} \mid X_T = x_T)$ for $x_T \notin A$ but differing on $A$ (including distributions with altered conditional independences among $X_{\setminus T}$) induces the exact same observed-data law while $P'(X) \neq P(X)$; hence $P(X)$ and the Markov equivalence class of $G$ are not nonparametrically identified.

\emph{Part (b):} Write $E[X_{\setminus T} \mid X_T] = a + \beta X_T$ and $\operatorname{Cov}(X_{\setminus T} \mid X_T) = \Omega$. By Part~(a), the conditional law of $X_{\setminus T}$ given $X_T = x_T$ is identical in the selected and unselected populations for every $x_T$ in the selected support; hence $a$, $\beta$, and $\Omega$ are identical in both populations whenever $\sigma_{T,\mathrm{sel}}^2 > 0$. By the laws of total expectation and covariance, $\operatorname{Cov}(X_{\setminus T}, X_T) = \beta\,\operatorname{Var}(X_T)$ and $\operatorname{Cov}(X_{\setminus T}) = \beta\beta^\top \operatorname{Var}(X_T) + \Omega$ in both populations. Evaluating on the selected population identifies $\beta = \Sigma_{\mathrm{sel},\setminus T,T}/\sigma_{T,\mathrm{sel}}^2$ and $\Omega = \Sigma_{\mathrm{sel},\setminus T} - \beta\beta^\top\sigma_{T,\mathrm{sel}}^2$; substituting into the unselected population with $\sigma_T^2$ from the candidate pool (with $\beta_T = 1$) gives $\Sigma - \Sigma_{\mathrm{sel}} = (\sigma_T^2 - \sigma_{T,\mathrm{sel}}^2)\,\Sigma_{\mathrm{sel},\cdot T}\Sigma_{\mathrm{sel},T\cdot}/\sigma_{T,\mathrm{sel}}^4$ (and similarly $\mu = \mu_{\mathrm{sel}} + \beta(\mu_T - \mu_{T,\mathrm{sel}})$) without dividing by $\pi$. Under Gaussian (or linear) faithfulness, partial correlations of $\Sigma$ identify the Markov equivalence class of $G$, and the plug-in estimator is $\sqrt{n}$-consistent by the delta method.
\end{proof}

\begin{proposition}[reweighting and full-observation regimes]\label{prop:ipw}
\begin{enumerate}
\item[(a)] \emph{Two-phase IPW ($T$ known by design):} Under the two-phase setting of Proposition~\ref{prop:ignorable}(a), if $\pi(x_T) = P(I = 1 \mid X_T = x_T) > 0$ almost everywhere, weighting the selected units ($I = 1$) by $1/\pi(X_T)$ recovers the unselected distribution $P(X)$ without assuming linearity of $P(X_{\setminus T} \mid X_T)$. If $\pi(x_T) = 0$ on a set of positive probability, no reweighting estimator exists.
\item[(b)] \emph{Full-observation endogenous context ($X$ and $I$ observed for all units):} Suppose $(X, I)$ is recorded for all units ($I \in \{0, 1\}$), the candidate system inputs $X_{\mathrm{pre}}$ precede $I$ in a known causal ordering (e.g.\ $\mathrm{ch}_{G^+}(I) = \emptyset$ in F1 or $X_t \prec I_t \prec X_{t+1}$ in F3), and the context mechanism is strictly stochastic ($0 < P(I = 1 \mid X_T = x_T) < 1$ almost everywhere) so that $P(X, I)$ is Markov and faithful to $G^+$ (unlike deterministic truncation $s = 0$, which violates faithfulness on $G^+$). Then the context parents $T = \pa_{G^+}(I) \cap X$ are identifiable from $(X_{\mathrm{pre}}, I)$, and conditioning on $X_T$ (or weighting all units by $P(I)/P(I \mid X_T)$) removes the incoming edges $T \to I$ and identifies the same interventional Markov equivalence class as when $I$ is an exogenous regime.
\end{enumerate}
\end{proposition}

\begin{proof}
\emph{Part (a):} By $I \indep X_{\setminus T} \mid X_T$, $P(I = 1 \mid X) = \pi(X_T)$, so selected units have density $P(x \mid I = 1) = P(x)\,\pi(x_T)/p$. For any integrable $g$ and $\pi > 0$ almost everywhere, $E[p\,g(X)/\pi(X_T) \mid I = 1] = \int g(x)\,\frac{p}{\pi(x_T)}\,\frac{P(x)\,\pi(x_T)}{p}\,dx = E[g(X)]$, and the self-normalised (H\'ajek) estimator is consistent by the law of large numbers. Conversely, if $\pi = 0$ on $A$ with $P(X_T \in A) > 0$, taking $g = \mathbf{1}\{X_T \in A\}$ gives $E[g(X)] > 0$ whereas $g = 0$ on all selected units, so $E[w(X)\,g(X) \mid I = 1] = 0$ for every weight function $w$.

\emph{Part (b):} Because every node in $X_{\mathrm{pre}}$ precedes $I$, $I$ has no descendants in $X_{\mathrm{pre}}$. By Markovity and faithfulness on $G^+$, $X_j \in \pa_{G^+}(I)$ if and only if $X_j \not\indep I \mid X_{\mathrm{pre}} \setminus \{X_j\}$, uniquely identifying $T = \pa_{G^+}(I) \cap X$. From the Markov factorization $P(X, I) = P(I \mid X_T)\prod_{j=1}^d P(X_j \mid \pa_{G^+}(X_j))$ and $0 < P(I = 1 \mid X_T = x_T) < 1$, weighting by $P(I)/P(I \mid X_T)$ (or adjusting for $X_T$ via g-computation; \citealp{robins1986}) yields $\tilde P(X, I) = P(I)\prod_{j=1}^d P(X_j \mid \pa_{G^+}(X_j))$, the distribution of the mutilated graph $G^+_{\underline{T \to I}}$ with $I$ exogenous \citep{mooij2020jci}.
\end{proof}

For nonparametric reweighting in Proposition~\ref{prop:ipw}(a), strict positivity ($\pi > 0$) is still not sufficient in finite samples: consistent covariance estimation at $\sqrt{n}$ rates requires the weights to have finite variance. Under probit selection, this requirement yields a sharp phase transition.

\begin{corollary}[finite-variance boundary for IPW]\label{cor:boundary}
Let $X_T \sim N(\mu, \sigma^2)$ and select units according to $X_T + s\sigma Z > c$ with $Z \sim N(0, 1)$ independent of $X_T$, so that $\pi(x) = \Phi\!\left(\frac{x - c}{s\sigma}\right)$ and the selection proportion is $p = P(I = 1)$. The normalized inverse-probability weights $w = p/\pi(X_T)$ of the selected units have finite variance if and only if $s > 1$, or $s = 1$ and $p > 1/2$.
\end{corollary}

\begin{proof}
Among selected units, $X_T$ has density $\varphi_\sigma(x - \mu)\,\pi(x)/p$, so the second moment of $w$ in the selected population is
$E_{\mathrm{sel}}[w^2] = p \int_{-\infty}^{\infty} \varphi_\sigma(x - \mu)/\pi(x)\,dx$.
Because $\pi(x) \to 1$ as $x \to +\infty$, the integrand is integrable on $[a, \infty)$ for any finite $a$, and finiteness is governed by the left tail $x \to -\infty$. Writing $u = (x - c)/(s\sigma) \to -\infty$, Mills' ratio gives $\pi(x) \sim \varphi(u)/|u|$, hence (taking $\mu = 0$ without loss of generality)
\[
\frac{\varphi_\sigma(x)}{\pi(x)} \asymp |u|\exp\!\left(\frac{(1 - s^2)\,x^2 - 2 c x + c^2}{2 s^2 \sigma^2}\right).
\]
For $s > 1$ the quadratic coefficient $1 - s^2$ is negative, so the exponent tends to $-\infty$ quadratically as $x \to -\infty$ and the integral converges. For $s < 1$ the exponent tends to $+\infty$ and the integral diverges. In the boundary case $s = 1$, the quadratic term vanishes and the exponent reduces to $(c^2 - 2cx)/(2\sigma^2)$: as $x \to -\infty$, it tends to $-\infty$ linearly (convergence) if $c < 0$, and to $+\infty$ (divergence) if $c > 0$; for $c = 0$ the exponential factor is $1$ and the integrand grows like $|u|$ (divergence). Since $c = \sigma\sqrt{1 + s^2}\,\Phi^{-1}(1 - p)$, we have $c < 0$ if and only if $p > 1/2$. Selection on the lower tail is symmetric.
\end{proof}

\paragraph{Consequence: reweighting versus model-based extrapolation.} Corollary~\ref{cor:boundary} and Proposition~\ref{prop:ignorable}(b) establish a sharp contrast between nonparametric reweighting and model-based covariance adjustment. Truncation ($s = 0$) induces the strongest Berkson bias while violating positivity, making IPW impossible; for $0 < s \le 1$ with $p \le 1/2$, $\pi(x) > 0$ so IPW is unbiased in expectation, but $\operatorname{Var}_{\mathrm{sel}}(w) = \infty$ and the Kish effective sample share collapses toward zero as $n$ grows (remaining stable near $0.55$ at $s = 2, p = 0.2$ from $n = 2\cdot 10^3$ to $5\cdot 10^4$, decaying slowly at $s = 1$, and collapsing at $s = 0.5$; \cref{fig:ipw}). Thus, the bias is largest precisely where reweighting fails. By contrast, when the linear homoscedastic structure of Proposition~\ref{prop:ignorable}(b) holds, the Pearson--Aitken plug-in correction avoids dividing by $\pi(X_T)$ altogether and extrapolates across the selection threshold with $\sqrt{n}$-consistency even at $s = 0$.

\section{Corrections and diagnostics}\label{sec:corrections}

\paragraph{C1: augmented graph.} One indicator node per non-observational regime is added to the variable set, and FCI is run on the pooled data \emph{without} forbidding system $\to$ context edges so that the context's parents in $X$ can be learned from the data. This corresponds to JCI-FCI \citep{mooij2020jci} with Assumption~1 removed and serves as a baseline structural adjustment rather than a new estimator. While C1 correctly places the context node downstream of $T$, the pooled system variables remain a selection-tilted mixture weighted by $\pi(X_T)$, leaving the spurious adjacencies among $\anc(T)$ largely intact (\cref{sec:synthetic}).

\paragraph{C2: inverse probability weighting.} In the two-phase measurement setting where $X_T$ is recorded for all candidates ($I \in \{0, 1\}$) and $X_{\setminus T}$ only for selected units ($I = 1$), we fit $\pi(x) = P(I = 1 \mid X_T = x)$ via probit regression on all candidates, weight the selected units by $1/\hat\pi(X_T)$ (Proposition~\ref{prop:ipw}a), and run constraint-based discovery on the weighted sample covariance using Fisher-$z$ tests calibrated at the Kish effective sample size $n_{\mathrm{eff}} = (\sum_i w_i)^2 / \sum_i w_i^2$ \citep{kish1965}. An oracle variant uses the ground-truth $\pi$.

\paragraph{C3: model-based covariance corrections using candidate pools or genotypes.} When IPW fails because selection is sharp ($s \le 1$) or across breeding cycles (F2), we contrast two model-based covariance corrections:
\begin{enumerate}
\item[(a)] \emph{Pearson--Aitken candidate-pool adjustment:} When the selection variable (or selection index $W$) is recorded for all candidates in a generation (stored as \texttt{pools} in our generator) while $X_{\setminus T}$ is measured only on selected units, Proposition~\ref{prop:ignorable}(b) yields a closed-form plug-in estimator of the unselected covariance matrix:
\[
\hat\Sigma_{\mathrm{PA}} = \hat\Sigma_{\mathrm{sel}} + \frac{\hat\sigma_{T,\mathrm{pool}}^2 - \hat\sigma_{T,\mathrm{sel}}^2}{\hat\sigma_{T,\mathrm{sel}}^4}\,\hat\Sigma_{\mathrm{sel},\,\cdot T}\,\hat\Sigma_{\mathrm{sel},\,T\cdot}
\]
(or replacing $\hat\Sigma_{\mathrm{sel},\,\cdot T}$ and $\hat\sigma_T^2$ with $\widehat{\operatorname{Cov}}_{\mathrm{sel}}(X, W)$ and $\hat\sigma_W^2$ when selection acts on an index $W$ recorded across the pool, projecting $\hat\Sigma_{\mathrm{PA}}$ onto the positive-definite cone if needed and running discovery at sample size $n$). Because $\hat\Sigma_{\mathrm{PA}}$ extrapolates linearly rather than reweighting by $1/\hat\pi$, it remains well-conditioned under hard truncation ($s = 0$) and in the $0 < s \le 1$ regime where IPW has infinite variance.
\item[(b)] \emph{Genomic covariance separation (Valente-style):} When unselected candidates and the selection index are unrecorded (as in typical public genotype releases), we follow \citet{valente2010} in the linear mixed model $Y = U + E$ with $\operatorname{vec}(U) \sim N(0, \Sigma_g \otimes K)$ and $\operatorname{vec}(E) \sim N(0, \Sigma_e \otimes I_n)$, where the tetraploid genomic relationship matrix $K = Z Z^\top / \bigl(4\sum_{\ell=1}^m p_\ell(1-p_\ell)\bigr)$ ($Z_{i\ell} = M_{i\ell} - 4p_\ell$) is computed from allele dosages $M \in \{0,1,2,3,4\}^{n \times m}$ \citep{vanraden2008}. We estimate $\hat\Sigma_g$ entrywise by multi-trait Haseman--Elston moment regression \citep{haseman1972} of centred cross-products $Y_{ip}Y_{jq}$ on $K_{ij}$ over distinct pairs $i \neq j$, set $\hat\Sigma_e = \widehat{\operatorname{Cov}}(Y) - \overline{K_{ii}}\,\hat\Sigma_g$ (projected onto the positive-definite cone), and run PC on $\hat\Sigma_e$ at a half-sample jackknife effective sample size. Note that running PC on individual BLUP residuals $\hat E = Y - \hat U$ is invalid: because shrinkage ($\hat U = HY$, $H \neq I$) leaves unshrunk genetic variation in $\hat E = (I - H)U + (I - H)E$, its sample covariance mixes $\Sigma_g$ back in via $\frac{1}{n}\operatorname{tr}[(I-H)K(I-H)^\top]\Sigma_g$. While operating on $\hat\Sigma_e$ requires no data on culled candidates, subtracting $\hat\Sigma_g$ severely reduces effective sample size within a single population and fails when generations are pooled because selection shifts population genetic means (\cref{sec:synthetic,sec:alfalfa}).
\end{enumerate}

\paragraph{Diagnostic 1: ancestor excess.} Let $E^{(p)}$ denote the set of extra adjacencies (edges absent from the true skeleton) returned by a discovery method on data selected at proportion $p$, and let $A_T = \{\{i, j\} : i, j \in \anc(T)\}$ be the pairs of ancestors of $T$. Finite-sample discovery methods produce occasional false edges between correlated nodes even without selection, and ancestors of a shared descendant are more correlated than arbitrary node pairs, so comparing against random non-edges would overstate selection bias. We therefore report the \emph{paired ancestor excess} $|E^{(p)} \cap A_T| - |E^{(1)} \cap A_T|$ evaluated on the exact same graph, edge weights, and noise realization (shared across selection settings by common random seeds).

\paragraph{Diagnostic 2: estimated intervention targets.} Multi-context methods with unknown intervention targets, such as UT-IGSP \citep{squires2020utigsp}, estimate which nodes experienced distributional shifts across regimes. Under F1, conditioning on $T$ alters the marginal and conditional distributions of every node in $\anc(T)$; we therefore partition the estimated intervention targets into $\{T\}$, $\anc(T)$, and all remaining nodes.

\paragraph{Diagnostic 3: distance to the target.} We compare the distribution of shortest-path distances in the true skeleton from each extra edge's endpoints to $T$ against the corresponding distance distribution for random non-edges.

\section{Synthetic experiments}\label{sec:synthetic}

\paragraph{Setup.} We generate Erd\H{o}s--R\'enyi DAGs with $d = 10$ nodes and expected degree $k = 3$ (edge probability $k/(d-1)$ along a random causal order), parameterised as linear Gaussian SEMs $x = xW + e$ with edge weights drawn uniformly from $\pm U[0.5, 2]$ and exogenous noise standard deviations from $U[0.5, 1.5]$. All static datasets are standardised with a global $z$-score transform prior to structure learning to prevent varsortability shortcuts \citep{reisach2021beware}. In each graph, a single target node $T$ is designated among sources, mediators, or sinks. Selection follows the divergent design of the A1 alfalfa panel (\cref{sec:alfalfa}): candidates are drawn until $n$ units are selected under index $W = X_T + s\,\sigma_T Z > c$ (high) or $< -c$ (low), where $c = \sigma_T\sqrt{1+s^2}\,\Phi^{-1}(1-p)$ so the population selection proportion is $p$ and the selected population covariance follows the closed form of \citet{aitken1935}, $\Sigma_{\mathrm{sel}} = \Sigma - \Sigma_{\cdot T}\Sigma_{T\cdot}(1 - v)/\sigma_W^2$ with $v = 1 + a\lambda - \lambda^2$, $a = c/\sigma_W$, and $\lambda = \varphi(a)/(1-\Phi(a))$. Regime~0 is an unselected random sample ($p = 1$), while regimes~1 and~2 retain the top and bottom proportion $p$ ($s = 0$ is strict truncation). We vary $n \in \{300, 1000, 3000\}$ per regime and $p \in \{1, 0.5, 0.2, 0.05\}$ across $20$ paired seeds per setting. We evaluate PC and FCI (Fisher-$z$, $\alpha = 0.01$; \texttt{causal-learn}, \citealp{spirtes2000causation,zheng2024causallearn}), GES (BIC; \citealp{chickering2002ges}), and DAGMA ($\lambda_1 = 0.02$, threshold $0.3$; \citealp{bello2022dagma}) on a single selected regime and on pooled regimes, alongside GIES with declared targets (BIC; \citealp{hauser2012gies}), UT-IGSP ($\alpha = \alpha_{\mathrm{inv}} = 10^{-3}$; \citealp{squires2020utigsp}), and JCI-FCI (orienting context $\to$ system; \citealp{mooij2020jci}). SHD is scored against the true DAG, its CPDAG \citep{meek1995}, or PAG ancestral consistency (counting bidirected edges on truly confounded pairs in $\anc(T)\cup\{T\}$ as correct). Code and reproducible pipelines (\texttt{make all}, deterministic \texttt{PYTHONHASHSEED}) are available at \url{https://github.com/yangminglee/endocd}.

\begin{figure*}[t]
\centering
\includegraphics[width=0.7\textwidth]{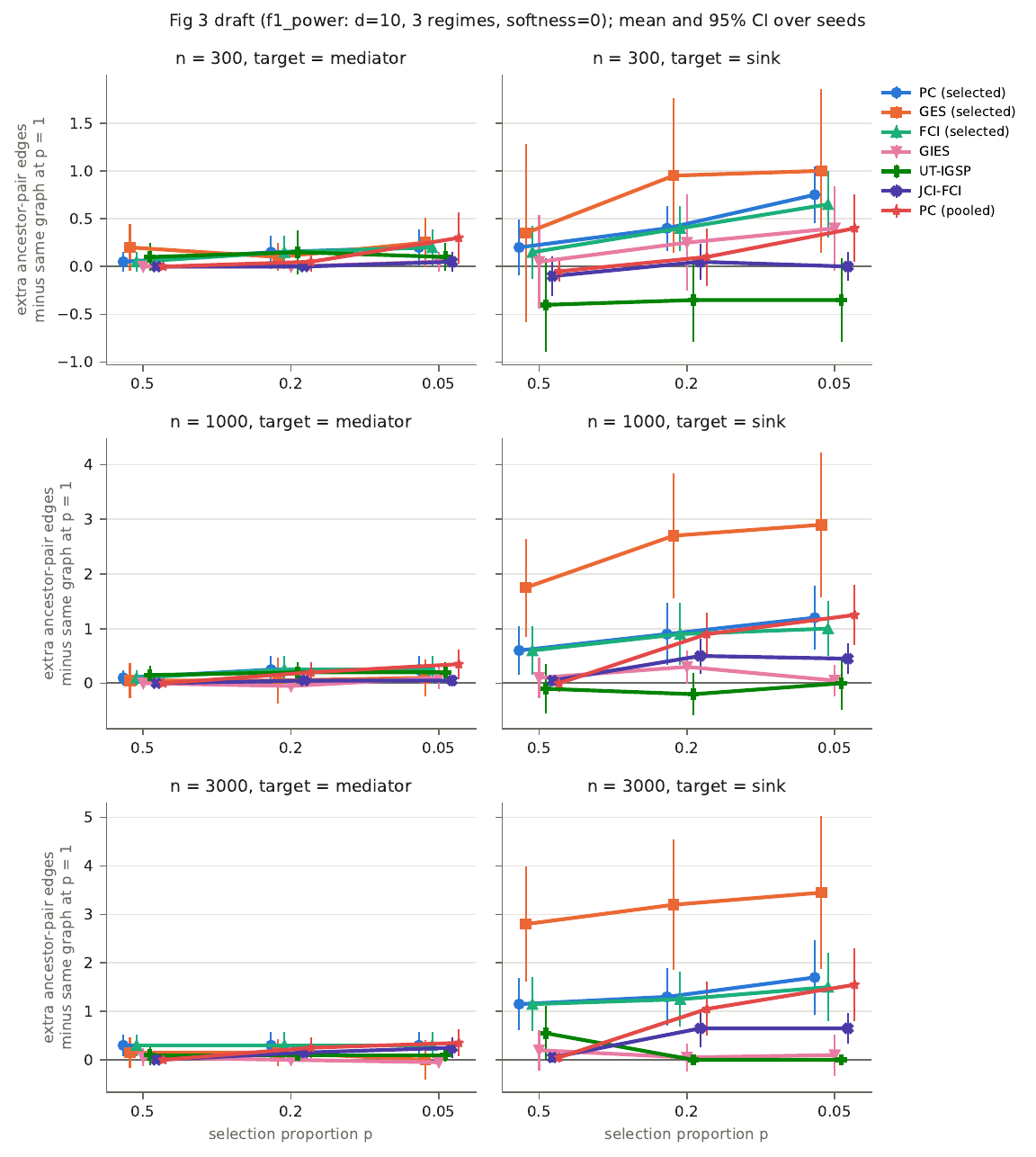}
\caption{F1 under truncation selection ($s = 0$). Paired ancestor excess (extra edges joining two nodes in $\anc(T)$ minus the count on the same graph without selection) by discovery method, sample size $n$ (rows), and target position (columns); mean and 95\% CI over 20 seeds.}
\label{fig:f1}
\end{figure*}

\paragraph{F1: errors concentrate among the target's ancestors (\cref{fig:f1}).}
When $T$ is a sink under truncation selection ($s = 0$, $p = 0.05$), running PC on a single selected population adds $0.75$, $1.2$, and $1.7$ extra edges among $\anc(T)$ at $n = 300, 1000, 3000$ beyond its false positives on the identical unselected graphs; GES adds $1.0$, $2.9$, and $3.45$. Because selection-induced Berkson dependence is a population property of the selected regime, the ancestor excess grows with sample size $n$ as conditional independence tests gain power to detect it (whereas at $d = 20, n = 300$, false-negative missing edges dominate overall SHD). When $T$ is a mediator (fewer ancestors), the paired excess drops to approximately $0.3$, and when $T$ is a source ($\anc(T) = \emptyset$), the excess is zero. Naive pooling of high and low selected regimes creates opposite between-group correlations that grow monotonically with selection intensity: PC on the pooled data adds $0.4$, $1.25$, and $1.55$ ancestor edges across $n$, whereas single-regime analyses are already near saturation by $p = 0.5$. Introducing selection noise ($s = 1$) roughly halves the bias (reducing GES ancestor excess to $1.85$ at $n = 3000$).

\begin{figure*}[t]
\centering
\includegraphics[width=0.85\textwidth]{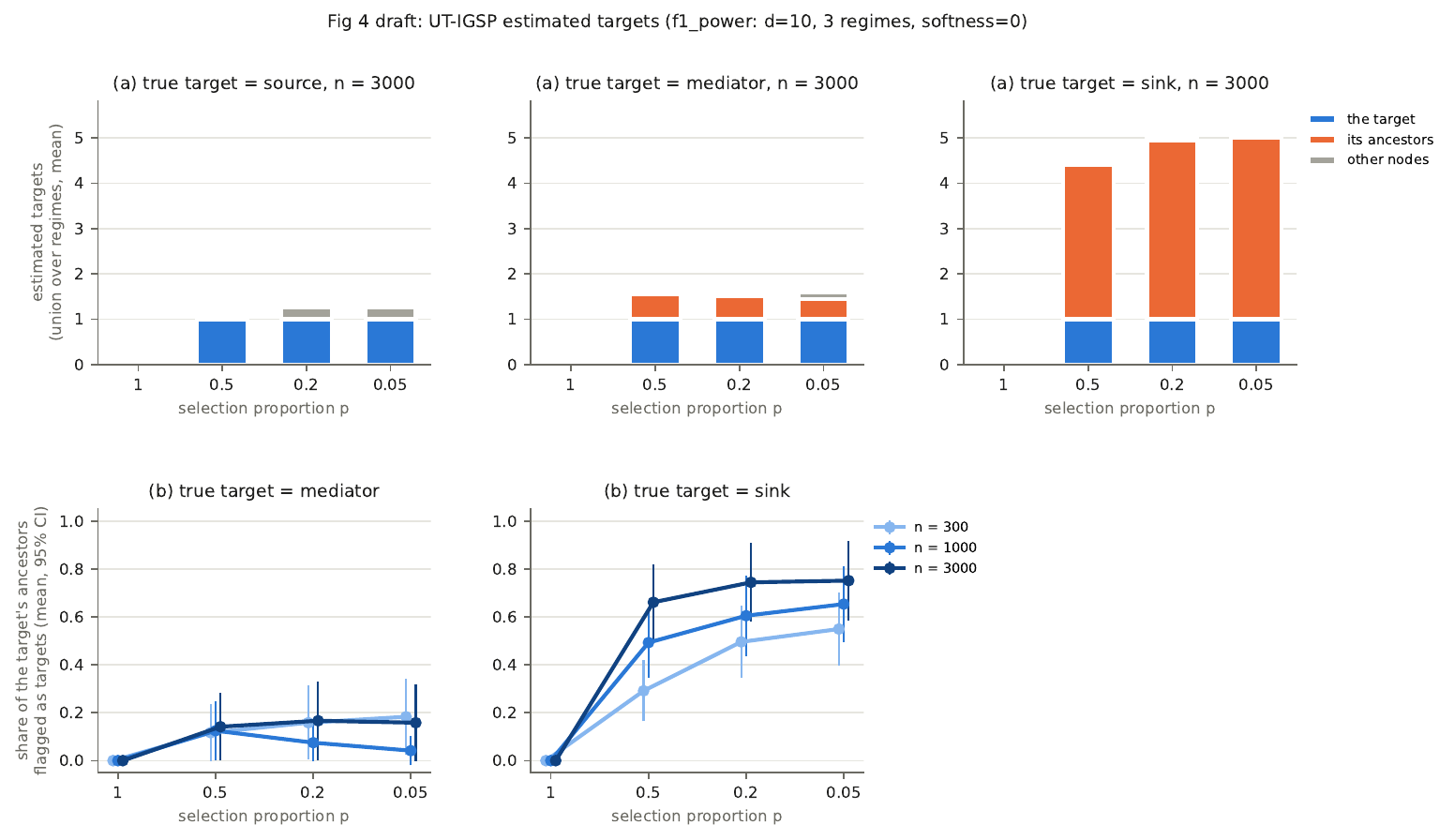}
\caption{UT-IGSP estimated intervention targets under F1 ($s = 0$). (a) Target composition at $n = 3000$ across selection proportions $p$; (b) fraction of $\anc(T)$ flagged as intervention targets as a function of sample size $n$.}
\label{fig:targets}
\end{figure*}

\paragraph{Multi-regime methods shift the error into estimated targets (\cref{fig:targets}).}
Multi-context algorithms (GIES, UT-IGSP, and JCI-FCI) add almost no spurious edges among $\anc(T)$ in the system graph (paired excess $0.1$, $0.0$, and $0.65$ at $n = 3000$). Instead, UT-IGSP absorbs the selection-induced distribution shifts by declaring the ancestors of $T$ to be direct intervention targets: for a sink target at $p = 0.05$, it reports on average $1.0$ true target, $4.0$ ancestor nodes, and only $0.05$ non-ancestor nodes, flagging $75\%$ of $\anc(T)$ as intervened on at $n = 3000$ ($55\%$ at $n = 300$). When $T$ is a source, UT-IGSP identifies $T$ alone. Thus, the error occupies the exact same ancestral locus as in single-regime methods, expressed in the currency of false intervention targets rather than false edges.

\begin{figure*}[t]
\centering
\includegraphics[width=0.95\textwidth]{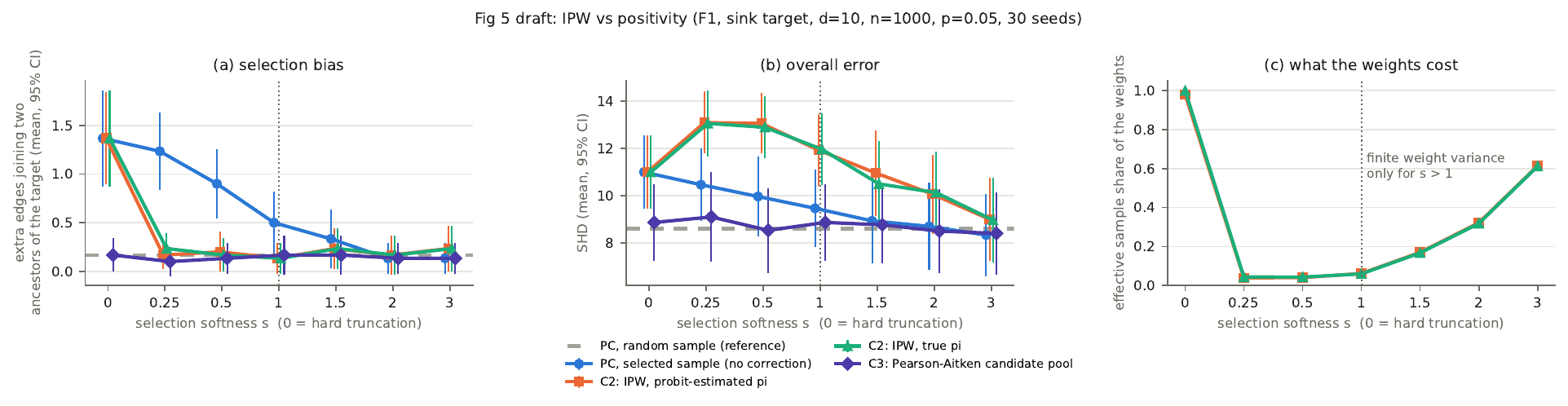}
\caption{Corrections across the positivity boundary ($d = 10$, sink target, $n = 1000$, $p = 0.05$, 30 seeds): inverse probability weighting (C2, estimated and true $\pi$) and the Pearson--Aitken candidate-pool correction (C3(a)). (a) Paired ancestor excess; (b) overall SHD; (c) Kish effective sample share $n_{\mathrm{eff}}/n$ of the IPW weights (C3(a) uses no weights). Dashed vertical line marks $s = 1$, below which IPW weights have infinite variance (Corollary~\ref{cor:boundary}).}
\label{fig:ipw}
\end{figure*}

\paragraph{What corrections can and cannot repair (\cref{fig:ipw}).}
For a sink target with $n = 1000$ and $p = 0.05$, strict truncation ($s = 0$) causes the probit propensity fit to separate the data so that all selected units receive weights near one, leaving the ancestor bias untouched ($1.37$ extra edges, identical to the uncorrected run). In the infinite-variance regime $s = 0.5$ ($s \le 1$), IPW removes the ancestor excess on average ($0.20$ vs.\ $0.90$ uncorrected; unselected baseline $0.17$), but the Kish effective sample share collapses to $4\%$ and overall SHD degrades from $10.0$ to $13.1$, exactly as Corollary~\ref{cor:boundary} predicts. Past the finite-variance boundary $s > 1$ the effective sample share recovers ($32\%$ at $s = 2$) and IPW's SHD approaches the reference ($10.1$ at $s = 2$, $9.0$ at $s = 3$, against $8.6$), but there the uncorrected analysis is already nearly unbiased and has lower SHD ($8.7$ and $8.3$): at no selection strength does IPW improve SHD over doing nothing; it trades variance for bias. Using oracle propensities $\pi$ yields virtually identical curves to estimated $\hat\pi$, confirming that the bottleneck is weight variance rather than propensity estimation error. The Pearson--Aitken candidate-pool correction C3(a), which uses the same two-phase data but never divides by $\pi$, removes the bias at every selection strength, including truncation: its ancestor excess is $0.10$--$0.17$ across all $s$ (reference $0.17$) and its SHD stays at $8.4$--$9.1$ (reference $8.6$), with the same pattern at $n = 300$ and at $p = 0.2$. Where reweighting is impossible or has infinite variance, model-based extrapolation still works (Proposition~\ref{prop:ignorable}b). The comparison favours C3(a) by design: our SEMs are linear Gaussian, exactly the model it assumes, whereas IPW needs no model; under misspecified (e.g.\ nonlinear) dependence on $X_T$ the extrapolation would be biased. Meanwhile, the augmented-graph baseline C1 detects $T$ adjacent to the context node in $93\%$ of runs and places an arrowhead at $I$ ($T \to I$ or $T \circ\!\!\to I$) in $70\%$, but its ancestor excess remains unchanged from JCI-FCI ($0.50$ for both).

\paragraph{F2: inherited genetic confounding.}
Across two cycles of divergent selection seeded with real A1 founders (\cref{sec:alfalfa}), Bulmer disequilibrium within a single offspring population is modest: at heritability $h^2 = 0.6$, PC and FCI on C2~high ($n = 300$) add $0.15$ ancestor edges, and FCI marks $0.25$ of roughly $10$ truly confounded ancestor pairs as bidirected. Mechanistically, the sign-adjusted genetic correlation among $\anc(T)$ reaches $-0.05$ to $-0.07$ at $h^2 = 0.6$ ($n = 1000$ per generation), stabilizes within two to three breeding cycles, and attenuates at lower $h^2$. Substantial errors emerge when generations or divergent branches are pooled (PC $+0.75$, FCI $+0.45$ ancestor excess), while UT-IGSP again misattributes the shifts to $\anc(T)$ ($3.65$ ancestors flagged on average). Valente-style genomic covariance separation \citep{valente2010} does not resolve this: within a single population of $300$ plants, subtracting $\hat\Sigma_g$ shrinks the half-sample effective sample size to $12$--$44$ and leaves $9$--$12$ true edges missing (against $5.5$--$5.8$ for uncorrected PC), whereas across pooled populations whose genetic means were shifted by selection, it introduces $4.8$ extra edges at $p = 0.05$ (versus $0.8$ without selection).

\paragraph{F3: state-dependent policies in time series.}
We simulate a $10$-variable $\mathrm{VAR}(1)$ with contemporaneous effects $x_t = x_t W_0 + x_{t-1}W_\ell + e_t + \beta a_{t-1}\mathbf{1}_T$ (transition spectral radius $\le 0.8$) and policy $P(a_t = 1 \mid x_t) = \mathrm{sigmoid}((z_t - \text{threshold})/\tau)$ across three threshold regimes ($n = 500$, $20$ seeds), scoring methods against the latent projection $G_{\mathrm{proj}}$ of the unrolled graph onto recorded steps (evaluated with \texttt{tigramite} ParCorr at $\tau_{\max}=1, \alpha=0.01$ and DYNOTEARS at $\lambda=0.05$; \citealp{pamfil2020dynotears}). When the policy state is observed, decisions occur at the sampling rate ($m = 1$), and the policy is stochastic, our negative control holds: PCMCI+ \citep{runge2020pcmciplus} incurs only $0.02$ spurious action edges and recovers the policy input without loss. By contrast, declaring the action exogenous in J-PCMCI+ \citep{gunther2023jpcmci} reverses the policy edge in every run with a state-dependent policy ($\tau < \infty$), and hiding a policy input induces $1.0$ spurious outgoing action edges in PCMCI+ (which latent-aware LPCMCI, \citealp{gerhardus2020lpcmci}, reduces to $0.26$). Subsampling ($m = 2$, where $G_{\mathrm{proj}}$ rapidly gains contemporaneous bidirected edges) primarily causes false negatives (missing roughly two true edges per run) rather than false positives, and near-deterministic policies alone have a mild effect when the state is fully observed.

\section{Semi-synthetic and real alfalfa data}\label{sec:alfalfa}

\paragraph{Data.} The public A1 alfalfa panel \citep{medina2024,lee2026alfalfa,a1figshare} originates from two cycles of divergent recurrent selection for stem in vitro neutral detergent fiber digestibility (IVNDFD) in autotetraploid alfalfa (\emph{Medicago sativa}~L.; \citealp{xu2023agronomy}): an unselected base population C0 (UMN3097, formed by mixing six commercial cultivars) and divergently selected high$\times$high and low$\times$low populations across Cycles~1 and~2. The dataset provides $2{,}434$ DArTag SNP markers with physical chromosome coordinates across $1{,}502$ genotyped plants ($298$, $363$, $141$, $358$, and $342$ per population) and single-trait BLUPs for four agronomic stem traits across $500$ plants ($100$ per population). The selected digestibility index itself is not included in the public release.

\begin{figure*}[t]
\centering
\includegraphics[width=0.9\textwidth]{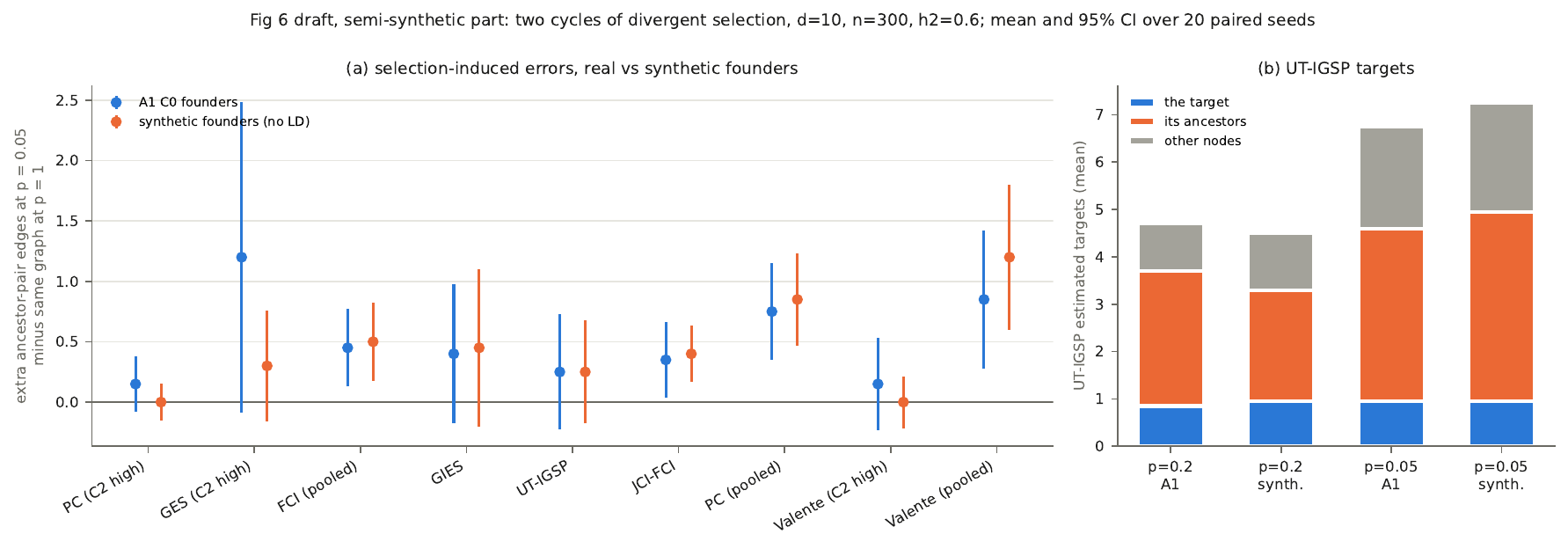}
\caption{Semi-synthetic F2 benchmark seeded with real A1 C0 founders versus synthetic founders without initial LD, paired by random seed across two cycles of divergent selection ($h^2 = 0.6$).}
\label{fig:semi}
\end{figure*}

\paragraph{Semi-synthetic benchmark.} We use the $298$ real C0 genotypes to seed a mechanistic autotetraploid breeding simulator: unphased founder allele dosages ($0$--$4$) are distributed across four homologous chromosomes at random (preserving individual dosages and between-marker dosage covariances), meiosis pairs homologs at random into two bivalents per chromosome with Poisson Haldane crossovers at $1\text{ cM/Mb}$ (matching \emph{M.~sativa} linkage maps; \citealp{kalo2000medicago,li2014saturated}; assuming no double reduction or preferential pairing), each SEM node is assigned $20$ disjoint additive QTL ($\mathrm{MAF} \ge 0.05$, $N(0,1)$ effects scaled so founder genetic variance is $h^2 s_j^2$ and environmental variance is $(1-h^2)s_j^2$), and selection of the top or bottom $\mathrm{round}(pN)$ plants on $T$ is followed by random equal-seed intermating for two divergent cycles. To isolate the impact of empirical founder population structure and linkage disequilibrium (LD), we pair every simulation seed with synthetic founders drawn independently from $\mathrm{Binomial}(4, f)$ at C0's allele frequencies (Hardy--Weinberg equilibrium, zero initial LD) under the exact same causal graphs, SEM weights, and QTL assignments. Across all discovery methods, there is no detectable difference between real C0 founders and synthetic LD-free founders: $95\%$ confidence intervals for paired differences in ancestor excess span zero, and UT-IGSP's target breakdown is nearly identical ($3.65$ vs.\ $4.0$ ancestors flagged at $p = 0.05$, $h^2 = 0.6$; \cref{fig:semi}). This reflects the rapid decay of LD in outcrossing C0 alfalfa (mean $r^2 = 0.04$ for marker pairs within $1\text{ Mb}$ and negligible background LD across chromosomes).

\begin{figure*}[t]
\centering
\includegraphics[width=\textwidth]{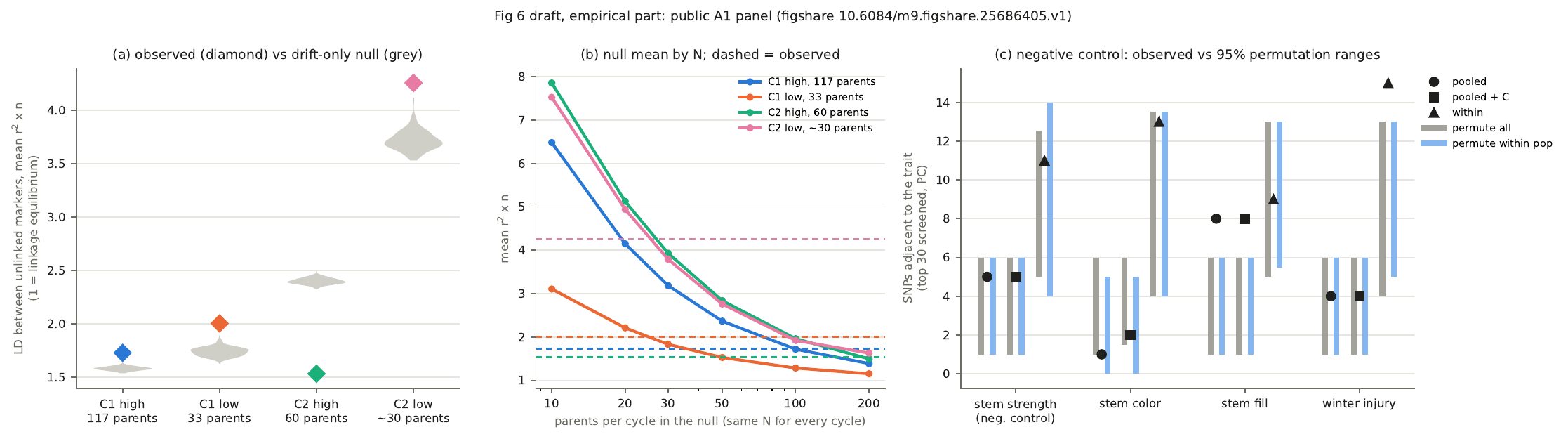}
\caption{Empirical evaluation on the public A1 alfalfa panel. (a) Cross-chromosome LD between unlinked markers: observed values (diamonds) versus the drift-only null simulated from documented parent counts per cycle; (b) drift-only null mean as a function of effective parent count per cycle; (c) number of SNPs adjacent to each stem trait after marginal top-30 screening and PC, compared against across-population and within-population permutation nulls.}
\label{fig:a1}
\end{figure*}

\paragraph{Linkage disequilibrium in the real panel.} Both Bulmer selection and finite-population genetic drift elevate LD between unlinked loci on different chromosomes. We compare the empirical cross-chromosome LD in the A1 populations against a drift-only forward simulation initialized from the real C0 genotypes using the documented numbers of intermated parents ($117$ high and $33$ low parents in Cycle~1; $60$ high and approximately $30$ low parents in Cycle~2) under equal-seed maternal contribution \citep{xu2023agronomy}. While C1~high, C1~low, and C2~low exhibit significantly greater cross-chromosome LD than the drift null (all $p < 0.005$; \cref{fig:a1}a,b), C2~high exhibits substantially \emph{less} LD than the drift null (observed $r^2 n = 1.53$ vs.\ null $2.35$--$2.46$), a pattern that neither selection nor pure drift from the recorded parent counts can generate. Because the demographic null model is rejected in C2~high, the excess LD in the remaining branches cannot be cleanly attributed to selection. Plausible explanations include a larger effective parent pool than documented, dosage imputation smoothing, or population label discrepancies between the breeding record and the public genotype release (where the C2 low$\times$low population is designated UMN4019 in \citealp{xu2023agronomy} but UMN4351 in the public archive). We therefore report the empirical marker-level Bulmer test as inconclusive at the scale of the A1 panel.

\paragraph{Negative control on empirical traits.} Among the four public phenotypes, stem strength has near-zero broad-sense heritability ($H^2 \approx 0.04$) and provides an empirical negative control. When we screen the top $30$ SNPs by marginal correlation and run PC (Fisher-$z$, $\alpha = 0.01$), the number of SNPs remaining adjacent to stem strength ($5$ pooled across populations, $11$ within populations) falls well inside two permutation nulls obtained by shuffling trait values across all plants or within populations ($P = 0.18$--$0.27$), whereas the heritable traits stem fill and winter injury significantly exceed both nulls ($P < 0.01$; \cref{fig:a1}c). Crucially, multi-cycle population structure does not inflate these adjacency counts: the across-population and within-population permutation nulls are nearly indistinguishable, and augmenting the graph with population indicator nodes leaves the counts unchanged.

\section{Clinical data: invariance across hospitals}\label{sec:eicu}

As ongoing work, we are extending the F3 evaluation to multi-center intensive-care records in the eICU Collaborative Research Database, constructing hourly vital-sign grids alongside explicit measurement-decision and treatment indicators across hospitals. Because underlying human cardiorespiratory physiology is invariant across intensive care units whereas clinical treatment and laboratory-ordering thresholds vary by institution, comparing hospital-specific graphs learned with and without conditioning on policy inputs provides a falsifiable test of endogenous-context corrections in the absence of ground-truth clinical graphs.

\section{Discussion}\label{sec:discussion}

\paragraph{Where the errors go.} Under within-generation selection (F1) and trans-generational breeding (F2), relaxing context exogeneity produces structural errors that concentrate specifically on the causal ancestors of the target variable $T$; in closed-loop time series (F3) they concentrate on the edges incident to the decision node. These errors manifest as spurious ancestor adjacencies when a single selected regime is analysed in isolation, as between-regime dependencies when divergently selected regimes are pooled, and as false intervention targets in unknown-target discovery methods such as UT-IGSP. Consequently, domain knowledge of which trait or state variable governs selection immediately tells an analyst which subgraph of a learned causal network is vulnerable to endogenous-context bias, even when the bias itself cannot be removed.

\paragraph{The positivity boundary.} In finite samples, positive selection probabilities ($\pi > 0$) do not guarantee that inverse-probability weighting can restore valid structure learning. By Corollary~\ref{cor:boundary}, probit selection yields finite-variance IPW weights if and only if the selection noise exceeds the selected trait's standard deviation ($s > 1$, or $s = 1$ with $p > 1/2$). Breeding programs that apply sharp truncation or high-intensity index thresholds, and clinical escalation protocols that trigger interventions near physiological thresholds, are likely to fall in the $s \le 1$, $p \le 1/2$ regime, where reweighting either fails outright or suffers a collapse of the effective sample size. In that regime the Pearson--Aitken candidate-pool correction remains effective, at the price of a linear model for the dependence on $X_T$; recording the selection variable for every candidate, not only for the selected ones, is what makes either correction possible.

\paragraph{Limitations.} Our synthetic and semi-synthetic benchmarks focus on linear Gaussian structural equation models and a single selected target $T$, whereas practical breeding indices often combine multiple traits simultaneously. In the autotetraploid genetic simulator, founder dosages are unphased and meiosis omits double reduction and preferential pairing. Furthermore, our Valente-style baseline relies on Haseman--Elston moment estimators rather than full multi-trait Bayesian mixed models, DAGMA exhibits minor floating-point sensitivity near its edge threshold, and the public A1 alfalfa panel is too small---and its historical pedigree records too incomplete---to separate selection-induced cross-chromosome LD from demographic drift.

\paragraph{Outlook.} Empirically testing Proposition~\ref{prop:ignorable} and candidate-pool conditioning (C3a) requires multi-generation datasets that record selection indices for both retained and culled candidates across thousands of genotyped lines. Large-scale public crop breeding programs with complete pedigree and selection records, together with multi-hospital clinical cohorts with varied practice policies (\cref{sec:eicu}), offer natural settings to validate these corrections at scale.

\end{document}